\documentclass[journal,twoside,web]{ieeecolor}
\usepackage{tmi}
\usepackage{cite}
\usepackage{amsmath,amssymb,amsfonts}
\usepackage[ruled,vlined]{algorithm2e}
\usepackage{graphicx}
\usepackage{multirow}
\usepackage{booktabs}
\usepackage[table,xcdraw]{xcolor}
\usepackage{stfloats}
\usepackage{textcomp}
\usepackage{url}
\usepackage{hyperref}
\usepackage[caption=false,font=footnotesize]{subfig}
\usepackage{comment}
\makeatletter\def\fnum@figure{{\color{subsectioncolor}\sf Fig.~\thefigure}}\makeatother

\def\BibTeX{{\rm B\kern-.05em{\sc i\kern-.025em b}\kern-.08em
    T\kern-.1667em\lower.7ex\hbox{E}\kern-.125emX}}
\begin{document}
\title{3D Few-Shot Medical Image Segmentation via Minimal-Context Annotation}
\author{
Huamin Wang,
Jianghao Wu,
Wenjun Liao,
Shichuan Zhang,
Rongzhao Zhang,
Jie Xu,
and Guotai Wang
\thanks{This work was supported in part by National Natural Science Foundation of China under grant 62671118, and in part by the Natural Science Foundation of Sichuan Province under grant 2025ZNSFSC0455.
(Corresponding author: Guotai Wang.)}
\thanks{Huamin Wang and Guotai Wang are with the School of Mechanical and
Electrical Engineering, University of Electronic Science and Technology of
China, Chengdu, China, and also with the Shanghai Artificial Intelligence
Laboratory, Shanghai, China
(e-mail: guotai.wang@uestc.edu.cn).}
\thanks{Jianghao Wu is with Monash University, Melbourne, VIC, Australia.}
\thanks{Wenjun Liao and Shichuan Zhang are with the Department of Radiation Oncology,
Sichuan Cancer Center, Radiation Oncology Key Laboratory of Sichuan Province,
Sichuan Clinical Research Center for Cancer, Sichuan Cancer Hospital and
Institute, University of Electronic Science and Technology of China,
Chengdu, China.}
\thanks{Rongzhao Zhang and Jie Xu are with the Shanghai Artificial
Intelligence Laboratory, Shanghai, China.}
}

\maketitle
\begin{abstract}
Few-shot medical image segmentation aims to reduce annotation burden by conditioning predictions on a small number of annotated support examples. However, extending few-shot segmentation to 3D volumes remains challenging: existing 2D support-conditioned methods typically process query slices independently, limiting volumetric consistency, whereas propagation-based volumetric methods provide intra-volume propagation but often assume query-volume-specific initialization.
In this work, we consider shared-support 3D few-shot segmentation, in which a single annotated 2D support slice is reused to segment multiple unseen 3D query volumes without requiring query-specific annotated context. Transferring target semantics from this shared external support to unseen query volumes requires robust cross-volume correspondence, while erroneous yet high-confidence query predictions may be amplified when reused as volumetric propagation anchors.
To address these challenges, we propose S2Vol, a framework that decouples cross-volume semantic conditioning from verified intra-volume propagation. First, a lightweight in-context segmentation module built on a frozen SAM2 backbone transfers target semantics from the shared support slice to each query volume and produces candidate slice-level predictions. Second, a two-stage verification strategy combines model confidence with cross-slice semantic consensus to identify reliable query-derived anchors before volumetric propagation. Experiments across in-domain CT, cross-domain CT, and cross-modality evaluation on MR show that S2Vol improves mean Dice scores over the best competing methods by 5.26, 5.03, and 12.44 percentage points, respectively. These results demonstrate the effectiveness of shared-support semantic transfer and verification-guided propagation for annotation-efficient 3D medical image segmentation. Code will be released in publication version.
\end{abstract}

\begin{IEEEkeywords}
In-context learning, Foundation Model,  Inference-time Verification, Volumetric Consistency.
\end{IEEEkeywords}

\begin{figure}[!t]
  \centering
  \includegraphics[width=\columnwidth]{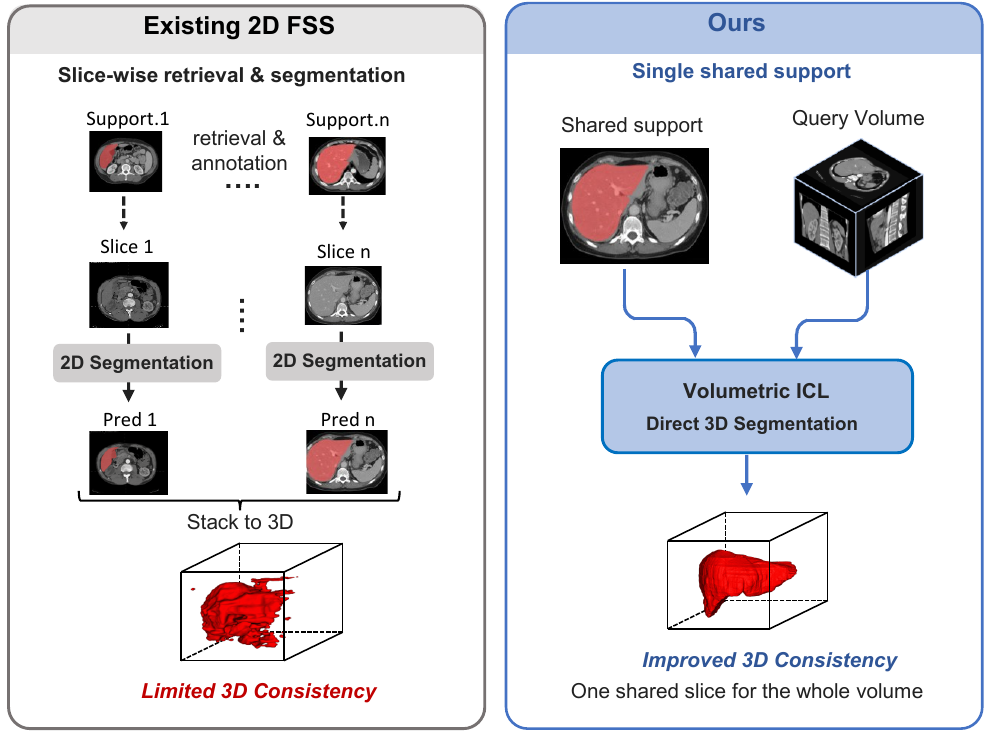}
\caption{Motivation for single-slice shared-support volumetric in-context segmentation. Left: Existing 2D in-context methods perform slice-wise segmentation with limited volumetric consistency. Right: S2Vol reuses a single shared support slice for volumetric in-context segmentation with improved 3D consistency.}
  \label{fig:abs_img}
\end{figure}

\section{Introduction}
\label{sec:intro}
\IEEEPARstart{M}{edical} image annotation is labor-intensive yet essential for developing reliable segmentation systems and supporting clinical diagnosis, treatment planning, and biomedical research. Recent advances in deep learning have substantially improved medical image segmentation, with fully supervised models such as nnU-Net~\cite{nnunet2021nm} achieving promising performance on well-curated benchmarks. However, deploying such models in practical clinical settings remains challenging due to variability across scanners, imaging protocols, institutions, and modalities. Collecting well-curated annotations for each new deployment scenario is costly, while conventional adaptation strategies, including domain adaptation ~\cite{da2019survey,sfda2024survey,wu2024fpl,wang2023sammed}, test-time adaptation~\cite{tta2021}, and parameter-efficient fine-tuning~\cite{gong20243dsam,paranjape2024svdsam,chen2023sam}, may still require additional annotations, optimization~\cite{incremental2021tmi}, or deployment-specific approaches~\cite{ye2023uniseg,cekmeceli2024vision,cheng2024unleashing}. These limitations motivate annotation-efficient segmentation paradigms that can generalize to new targets and imaging conditions with minimal manual input.

Few-shot medical image segmentation (FSS) provides a promising direction toward this goal. Rather than relying on large-scale dense annotations, FSS aims to segment query images using only a small number of annotated support examples~\cite{liu2024simple}. In 2D settings, annotated support slices can provide visual and semantic cues for segmenting unseen query slices. Representative approaches, including Squeeze~\cite{roy2020squeeze}, UniverSeg~\cite{butoi2023universeg}, Tyche~\cite{rakic2024tyche}, and MultiverSeg~\cite{wong2025multiverseg}, have demonstrated the potential of support-conditioned segmentation for reducing pixel-level annotation burden. However, these methods are primarily developed and evaluated at the image or slice level. In clinical practice, medical images are commonly acquired as 3D volumes, where successful segmentation requires not only accurate per-slice predictions but also spatial coherence across the volume.

A direct extension of 2D FSS to volumetric scans is to process query slices independently and assemble the resulting masks into a 3D prediction. However, such slice-wise inference ignores anatomical continuity across neighboring slices and can lead to fragmented or semantically inconsistent volumetric segmentations. Video object segmentation (VOS) models provide a natural alternative by treating a 3D volume as an ordered slice sequence and propagating information across slices~\cite{chen_acc_3d_sam2_tmi2025}. In particular, SAM2~\cite{ravi2024sam} introduces a memory-based tracking mechanism that enables sparse visual cues to be propagated throughout a sequence, making it attractive for annotation-efficient volumetric segmentation. Recent volumetric methods have therefore either extended support-conditioned segmentation through support retrieval~\cite{wang2025sam2search,bai2024revsam2} and cross-slice aggregation~\cite{he2025fatesam} or adapted VOS and related foundation models for intra-volume propagation~\cite{chen_acc_3d_sam2_tmi2025,he2025fatesam}. Nevertheless, support-conditioned volumetric methods may depend on multiple or retrieved support contexts, whereas propagation-based methods often require query-volume-specific prompts or initialization, limiting the extent to which a single annotation can be reused across unseen subjects.

Motivated by these limitations, we consider a shared-support 3D FSS setting, in which a single annotated 2D support slice is reused across multiple unseen 3D query volumes without requiring query-specific annotated context. This formulation allows the same annotation to be reused across multiple query subjects, avoiding repeated query-specific annotation. Unlike intra-volume propagation, where the annotated cue and the target volume belong to the same subject, shared-support segmentation must first establish semantic correspondence between an external support and each unseen query volume before query-derived predictions can reliably guide volumetric propagation. Such cross-volume transfer is challenging because anatomical appearance may vary substantially across subjects, acquisition protocols, domains, and modalities. Consequently, support-conditioned predictions may appear plausible and receive high model confidence while corresponding to incorrect anatomical structures. More critically, once erroneous predictions are reused as propagation anchors, local semantic errors may spread across neighboring slices and compromise the final 3D segmentation. Shared-support 3D FSS therefore requires both reliable cross-volume semantic transfer and robust identification of query-derived anchors before propagation.

To address these challenges, we propose S2Vol, a framework that decouples cross-volume semantic conditioning from verified intra-volume propagation. In the first stage, a lightweight in-context segmentation module (ICSM) is trained on top of a frozen SAM2 backbone to transfer target semantics from the shared external support to unseen query slices and generate candidate slice-level predictions. In the second stage, verification-guided volumetric inference identifies reliable query-derived anchors before propagation. Specifically, candidate predictions are first screened according to model confidence and then further verified through cross-slice semantic consensus. Only the verified anchors are incorporated into SAM2 tracking to recover the volumetric segmentation. By separating semantic transfer from volumetric propagation, S2Vol first localizes the externally defined target within each query volume and subsequently exploits spatial continuity while reducing the propagation of unreliable predictions.

The main contributions of this work are as follows:
\begin{itemize}
    \item We explore a shared-support 3D FSS setting in which a single annotated 2D support slice is reused to segment multiple unseen 3D query volumes, eliminating the need for per-volume annotated context at inference time.

    \item We develop a lightweight support-conditioned ICSM via a frozen SAM2 backbone to establish cross-volume semantic correspondence and transfer semantics from the shared external support to unseen query volumes.

    \item We introduce verification-guided volumetric inference that combines model confidence with cross-slice semantic consensus to identify reliable query-derived anchors before they are used for volumetric propagation.

    \item We validate S2Vol under in-domain CT, cross-domain CT, and cross-modality MR settings against diverse task-trained, pretrained in-context, and foundation-model-based methods, demonstrating consistent improvements in volumetric segmentation accuracy.
\end{itemize}

\section{Related Work}
\label{sec:related_works}
\subsection{Medical In-Context Segmentation}
Medical in-context segmentation (ICS) conditions query segmentation on annotated support examples. Early few-shot segmentation methods established support-query correspondence through feature matching and prototype learning; for example, Squeeze~\cite{roy2020squeeze} introduced support-guided feature fusion between conditioning and segmentation branches, while ALPNet~\cite{ouyang2022alpnet} explicitly learned anatomical prototypes for query prediction. MSFSeg~\cite{3dshot_miccai24} extended task-trained FSS to 3D volumes by retrieving multiple similar support slices or sequences for each query slice and aggregating them through multi-surrogate fusion. More recent ICS approaches have shifted toward learnable context interaction and large-scale pretraining. UniverSeg~\cite{butoi2023universeg} introduced a CrossBlock-based framework that uses support images and masks as context, Tyche~\cite{rakic2024tyche} modeled stochastic contextual variations, and MultiverSeg~\cite{wong2025multiverseg} unified in-context and interactive segmentation through diverse contextual inputs, including previously segmented image-mask pairs and user interactions. Show and Segment~\cite{gao2025show} further explored universal medical image segmentation through in-context examples. Foundation model-based methods have also leveraged pretrained visual representations for support-conditioned segmentation: Matcher~\cite{liu2023matcher} combines DINOv2~\cite{oquab2023dinov2} features with SAM for support-query feature matching, while FATE-SAM~\cite{he2025fatesam} adapts SAM2 for training-free 3D medical ICS by retrieving similar support slices as anatomical memory and aggregating adjacent-slice predictions to improve volumetric consistency. Overall, this line of work establishes target semantics through support context, but existing methods either operate primarily at the image or slice level or depend on multiple, retrieved, or query-dependent contexts, leaving cross-volume transfer from a single shared external support slice to multiple unseen 3D query volumes less explored.

\subsection{Propagation-Based Volumetric Segmentation}
Whereas support-conditioned FSS and ICS transfer target semantics from support examples, propagation-based volumetric segmentation primarily addresses intra-volume propagation after target initialization. Video object segmentation (VOS)~\cite{caelles2017one} provides a natural framework for propagating object masks across ordered frames, and medical segmentation methods have adapted this paradigm by treating 3D volumes as sequences of 2D slices. Early approaches focused on intra-volume propagation: Sli2Vol~\cite{sli2vol_miccai2021} explored self-supervised slice propagation for volumetric segmentation, while OneSeg~\cite{wu_one_seg2022} learned slice-to-slice correspondence to propagate a single annotated slice within the same volume. With the emergence of SAM2~\cite{ravi2024sam}, VOS-based volumetric segmentation has been increasingly explored through foundation models. RevSAM2~\cite{bai2024revsam2} uses reverse propagation for prompt-based medical image segmentation without fine-tuning, SAM2-ProMem~\cite{wang2025sam2search} improves propagation through stochastic connected-component tracking and dynamic memory search, and SLM-SAM 2~\cite{chen_acc_3d_sam2_tmi2025} incorporates short- and long-term memory modules with few-volume adaptation for volumetric annotation. Despite these advances, most propagation-based volumetric methods assume query-volume-specific initialization, such as an annotated slice, prompt, or query-derived memory. S2Vol instead transfers target semantics from a shared external support, generates candidate query predictions, verifies them to identify reliable query-derived anchors, and then performs intra-volume propagation.

\subsection{Inference-Time Verification and Reliability}
Several studies have improved segmentation reliability by selecting, validating, or refining contextual information at inference time. TECP~\cite{quan2024active_ICL} selects representative images for annotation to construct more informative support sets, Cross-prompting~\cite{miao2024cross} enforces consistency across automatically generated prompts to reduce prompt sensitivity, and SAM-U~\cite{sam_uncent_miccai23} estimates uncertainty from multiple box-prompt predictions to identify unreliable SAM outputs. For SAM2-based volumetric segmentation, SAM2-ProMem~\cite{wang2025sam2search} improves robustness through stochastic propagation and dynamic memory search, while related work in visual object tracking has explored reliability-aware memory updates, such as distractor-aware memory~\cite{videnovic2025distractor}, which suppresses distractor information through introspective memory selection. These approaches improve reliability through support selection, prompt consistency, uncertainty estimation, or memory refinement, but they do not explicitly verify whether support-conditioned query predictions are semantically reliable before being reused as volumetric propagation anchors. This distinction is particularly important under shared-support conditioning, where a plausible and high-confidence prediction may correspond to an incorrect anatomical structure. S2Vol performs confidence-based screening and cross-slice semantic verification before query-derived masks are incorporated into volumetric propagation.

\begin{figure*}[!t]
  \centering
  \includegraphics[width=\textwidth]{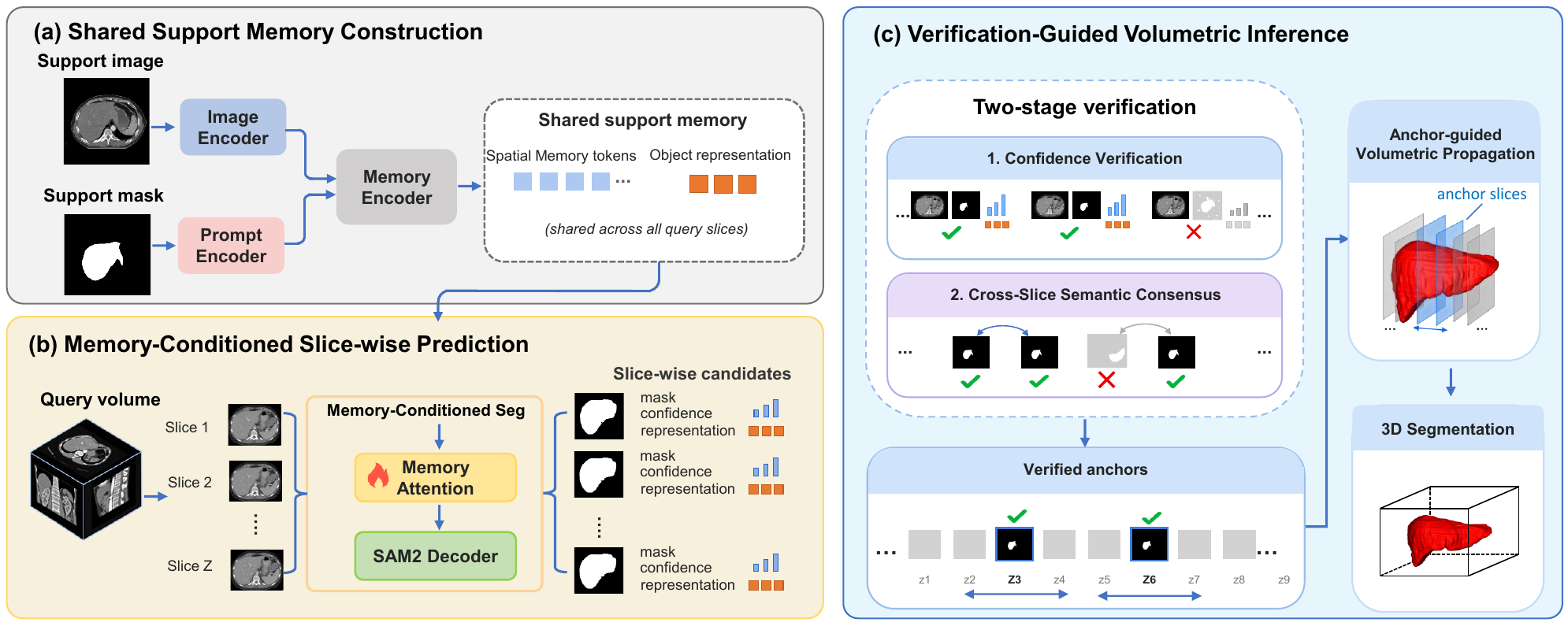}
  \caption{Overview of S2Vol for single-slice shared-support volumetric in-context segmentation.
  (a) Shared support memory construction from the annotated support image-mask pair. 
  (b) Memory-conditioned slice-wise prediction generates candidate masks, confidence scores, and object representations for the query volume. 
  (c) Two-stage verification selects reliable anchors for anchor-guided volumetric propagation and final 3D segmentation.}
  \label{fig:overview_img}
\end{figure*}

\section{Method}
\label{sec:method}
We consider a shared-support 3D few-shot segmentation setting. Given a one-shot support set
$\mathcal{S}=\{(I_s,Y_s)\}$, where $I_s$ is a single annotated 2D support slice and $Y_s$ is its corresponding binary mask, the same support set is reused to segment multiple unseen 3D query volumes without requiring query-specific annotated context. For an arbitrary query volume
$\mathcal{V}_q=\{I_q^z\}_{z=1}^{Z}$, where $I_q^z$ denotes the $z$-th query slice and $Z$ is the number of slices, the objective is to predict the volumetric segmentation
$\widehat{\mathcal{Y}}_q=\{\widehat{Y}_q^z\}_{z=1}^{Z}$.
The same support set $\mathcal{S}$ is shared across all query volumes, while inference is performed independently for each volume.

Fig.~\ref{fig:overview_img} illustrates the overall framework of S2Vol. The method decomposes shared-support volumetric segmentation into cross-volume semantic conditioning and verified intra-volume propagation. Given the shared support pair $(I_s,Y_s)$, S2Vol first constructs a support memory that conditions an in-context segmentation module (ICSM) to generate candidate slice-level predictions for the query volume. These predictions are not directly used for propagation. Instead, a two-stage verification procedure evaluates their model confidence and cross-slice semantic consistency to identify reliable query-derived anchors. Only the verified anchors are then incorporated into SAM2 tracking to recover the volumetric segmentation $\widehat{\mathcal{Y}}_q$.

\subsection{In-Context Segmentation Module (ICSM)}
\label{sec:iclm}

Given an annotated support pair $(I_s,Y_s)$ and an unlabeled query slice $I_q^z$, the frozen SAM2 image encoder extracts the image feature and positional encoding of an input slice $I$ as
\begin{equation}
\left(
F,
\boldsymbol{\pi}
\right)
=
E_I
\left(
I
\right),
\label{eq:image_encoding}
\end{equation}
where $E_I$ denotes the frozen SAM2 image encoder, $F_s$ and $F_q^z$ denote the image features of $I_s$ and $I_q^z$, respectively, and $\boldsymbol{\pi}_s$ and $\boldsymbol{\pi}_q^z$ denote their corresponding positional encodings.

\textcolor{nblue}{\textbf{Shared Support Memory Construction.}}
We adopt the frozen SAM2 memory encoder to encode the support image feature and
its binary mask into spatial memory:
\begin{equation}
\left(
\mathbf{T}_s,
\boldsymbol{\rho}_s
\right)
=
E_{\mathrm{Mem}}
\left(
F_s,
Y_s
\right),
\label{eq:reference_encoding}
\end{equation}
where $E_{\mathrm{Mem}}$ denotes the frozen SAM2 memory encoder,
$\mathbf{T}_s$ denotes the spatial memory tokens, and
$\boldsymbol{\rho}_s$ denotes their positional encoding. The corresponding object-level representation is obtained as
$\mathrm{obj}_s = D_{\mathrm{SAM2}}^{\mathrm{obj}}(F_s,Y_s)$, where
$D_{\mathrm{SAM2}}^{\mathrm{obj}}$ denotes the frozen SAM2 mask decoder. The support memory is represented as
$\mathcal{M}_s=
(\mathbf{T}_s,\boldsymbol{\rho}_s,\mathrm{obj}_s)$.

\textcolor{nblue}{\textbf{Memory-Conditioned Slice-Wise Prediction.}}
The Memory Attention module follows the four-layer architecture used in SAM2 tracking. Specifically, cross-attention projects query features into queries and support-memory tokens into keys and values. It conditions the query feature on the support memory as
\begin{equation}
\widetilde{F}_q^z
=
\mathcal{A}_{\theta}
\left(
F_q^z,
\boldsymbol{\pi}_q^z,
\mathcal{M}_s
\right),
\label{eq:memory_attention}
\end{equation}
where $\mathcal{A}_{\theta}$ denotes the MemoryAttention module with trainable parameters $\theta$, and $\widetilde{F}_q^z$ denotes the query feature after conditioning on the support memory.

The frozen SAM2 segmentation head predicts the query mask and its model
confidence:
\begin{equation}
\left(
\widehat{Y}_q^z,
\widehat{c}_q^z,
\mathbf{o}_q^z
\right)
=
D_{\mathrm{SAM2}}
\left(
\widetilde{F}_q^z
\right),
\label{eq:conditioned_prediction}
\end{equation}
where $D_{\mathrm{SAM2}}$ denotes the frozen SAM2 segmentation head,
$\widehat{Y}_q^z$ denotes the predicted binary mask,
$\widehat{c}_q^z$ denotes the model confidence score estimated by the IoU prediction head, and $\mathbf{o}_q^z$ denotes the corresponding mask output
token. The object-level representation $\mathrm{obj}_{q}^z$ is produced via an MLP projection $P_{\mathrm{obj}}(\mathbf{o}_q^z)$.

\textcolor{nblue}{\textbf{Optimization Objective.}}
The training loss combines the Dice loss with the boundary loss~\cite{kervadec2021boundary}:
\begin{equation}
\mathcal{L}_{\mathrm{train}}
:=
\mathcal{L}_{\mathrm{Dice}}
\left(\widehat{Y},Y\right)
+
\mathcal{L}_{\mathrm{Boundary}}
\left(\widehat{Y},Y\right),
\label{eq:training-loss}
\end{equation}
where $\widehat{Y}$ and $Y$ denote the predicted and ground-truth masks, respectively.

\subsection{Verification-Guided Volumetric Inference}
\label{sec:volumetric_inference}

During inference, the original support set $\mathcal{S}$ is encoded as the support memory $\mathcal{M}_s=(\mathbf{T}_s,\boldsymbol{\rho}_s,\mathrm{obj}_s)$. A query memory bank $\mathrm{Bank}_q$ is initialized to store the inference
state per query slice. S2Vol first predicts all query slices and then
applies confidence verification and cross-slice semantic consensus to
identify verified anchors. These anchors subsequently guide propagation over
the query volume to produce the final volumetric segmentation.

For each query slice $I_q^z$, the ICSM predicts an initial mask, model
confidence, and object-level representation conditioned on the support memory.
For conciseness, the operations defined in
Eqs.~\eqref{eq:image_encoding}--\eqref{eq:conditioned_prediction}
are summarized as
\begin{equation}
\left(
\widehat{Y}_{q,0}^z,
\widehat{c}_{q}^z,
\mathrm{obj}_{q}^z
\right)
=
\operatorname{ICSM}_{\theta}
\left(
I_q^z,
\mathcal{M}_s
\right),
\quad
z\in\{1,\ldots,Z\},
\label{eq:all_slice_prediction}
\end{equation}
where the subscript $0$ denotes the initial mask prediction before volumetric
propagation. The corresponding inference state is stored in the query memory
bank as
\begin{equation}
\mathrm{Bank}_q[z]
\leftarrow
\operatorname{State}
\left(
F_q^z,
\boldsymbol{\pi}_q^z,
\widehat{Y}_{q,0}^z,
\widehat{c}_{q}^z,
\mathrm{obj}_{q}^z
\right).
\label{eq:query_bank_update}
\end{equation}

\textcolor{nblue}{\textbf{Confidence Verification.}}
The first verification stage ranks all initial predictions by model confidence scores:
\begin{equation}
\mathcal{K}_c
=
\operatorname{Top}_{\tau_c}
\left(
\left\{
\widehat{c}_{q}^z
\right\}_{z=1}^{Z}
\right),
\label{eq:confidence_verification}
\end{equation}
where $\mathcal{K}_c$ denotes the confidence-verified slice indices and
$\tau_c$ denotes the proportion of candidates retained within each query
volume.

\textcolor{nblue}{\textbf{Cross-Slice Semantic Consensus.}}
To suppress high-confidence semantic outliers that may remain after confidence verification, the second verification stage evaluates cross-slice agreement among the object-level representations of the confidence-verified candidates.

Let
$\mathcal{G}_{\mathrm{all}}
=
\{\mathrm{obj}_q^z \mid z\in\mathcal{K}_c\}$
denote the complete set of confidence-verified semantic representations.
Since this stage performs binary semantic verification by distinguishing semantically consistent candidates from residual semantic outliers, the representations are clustered into 2 groups via $K$-medians:
\begin{equation}
\left\{
\mathcal{G}_1,
\mathcal{G}_2
\right\}
=
\operatorname{KMedian}
\left(
\mathcal{G}_{\mathrm{all}},
2
\right).
\label{eq:semantic_partition}
\end{equation}

Let $\boldsymbol{\mu}_g=\operatorname{Median}(\mathcal{G}_g)$ for
$g\in\{1,2,\mathrm{all}\}$, where $\operatorname{Median}(\cdot)$ denotes the
element-wise median. To identify the semantic-consensus group, the overall
median $\boldsymbol{\mu}_{\mathrm{all}}$ is considered the semantic center of
the confidence-verified candidates, and the cluster whose center is closest
to the overall median in $L_1$ distance is retained:
\begin{equation}
g^{*}
=
\arg\min_{g\in\{1,2\}}
\left\|
\boldsymbol{\mu}_g
-
\boldsymbol{\mu}_{\mathrm{all}}
\right\|_1.
\label{eq:semantic_group_selection}
\end{equation}

The corresponding slice indices form the verified-anchor set:
\begin{equation}
\mathcal{K}
=
\left\{
z\in\mathcal{K}_c
\mid
\mathrm{obj}_q^z
\in
\mathcal{G}_{g^{*}}
\right\}.
\label{eq:verified_anchor_indices}
\end{equation}

\textcolor{nblue}{\textbf{Verified-Anchor Volumetric Propagation.}}
Using the verified-anchor set $\mathcal{K}$, the query memory bank
$\mathrm{Bank}_q$ is first refined before volumetric propagation.
Specifically, the mask-conditioned memory states associated with rejected
candidates are removed, while their image features are retained.
The verified states are retained as propagation anchors, and the
tracker is then applied to the refined memory bank to propagate from these
anchors. The propagated predictions replace the rejected candidate
predictions and yield the final segmentation:
\begin{equation}
\widehat{\mathcal{Y}}_q
=
\operatorname{Tracker}
\left(
\mathrm{Bank}_q,
\mathcal{K}
\right).
\label{eq:volumetric_propagation}
\end{equation}

Algorithm~\ref{alg:volumetric_inference} details the complete inference-time pipeline.

\begin{algorithm}[!t]
\small
\caption{Verification-guided volumetric inference of S2Vol}
\label{alg:volumetric_inference}

\KwIn{One-shot support set
$\mathcal{S}=\{(I_s,Y_s)\}$; query volume
$\mathcal{V}_q=\{I_q^z\}_{z=1}^{Z}$; confidence-retention ratio
$\tau_c$}
\KwOut{Volumetric segmentation
$\widehat{\mathcal{Y}}_q
=
\{\widehat{Y}_q^z\}_{z=1}^{Z}$}

\BlankLine

Initialize the query memory bank
$\mathrm{Bank}_q\gets\varnothing$\;

Construct the support memory
$\mathcal{M}_s
=
(\mathbf{T}_s,\boldsymbol{\rho}_s,\mathrm{obj}_s)$
from the given support set $\mathcal{S}$\;

\ForEach{$z\in\{1,\ldots,Z\}$}{
    \tcp{memory-conditioned slice-wise prediction}
    $(F_q^z,\boldsymbol{\pi}_q^z)
    =
    E_I(I_q^z)$\;

    Predict
    $\widehat{Y}_{q,0}^z$,
    $\widehat{c}_{q}^z$, and
    $\mathrm{obj}_q^z$
    from $I_q^z$ conditioned on $\mathcal{M}_s$
    using Eq.~\eqref{eq:all_slice_prediction}\;

    Store the inference state of slice $z$ in
    $\mathrm{Bank}_q[z]$
    using Eq.~\eqref{eq:query_bank_update}\;
}

\tcp{stage 1: confidence verification}
Select the confidence-verified candidate indices
$\mathcal{K}_c$
using Eq.~\eqref{eq:confidence_verification}\;

\tcp{stage 2: cross-slice semantic consensus}
Construct
$\mathcal{G}_{\mathrm{all}}
=
\{\mathrm{obj}_q^z
\mid z\in\mathcal{K}_c\}$\;

Partition $\mathcal{G}_{\mathrm{all}}$ into
$\{\mathcal{G}_1,\mathcal{G}_2\}$
using $K$-medians clustering\;

Compute
$\boldsymbol{\mu}_g
=
\operatorname{Median}(\mathcal{G}_g)$
for $g\in\{1,2,\mathrm{all}\}$\;

Select the semantic-consensus group
$\mathcal{G}_{g^{*}}$
using Eq.~\eqref{eq:semantic_group_selection}\;

\tcp{verified-anchor selection}
Determine the verified-anchor indices
$\mathcal{K}$
from $\mathcal{G}_{g^{*}}$
using Eq.~\eqref{eq:verified_anchor_indices}\;

Determine the rejected candidate indices
$\mathcal{R}
=
\{1,\ldots,Z\}\setminus\mathcal{K}$\;

\tcp{memory-bank refinement}
Remove the mask-conditioned memory states associated with
$\mathcal{R}$ from $\mathrm{Bank}_q$,
while retaining their image features\;

\tcp{anchor-guided volumetric propagation}
Propagate from the verified anchor states
$\{\mathrm{Bank}_q[z]\}_{z\in\mathcal{K}}$
using $\operatorname{Tracker}$
to replace the rejected candidate predictions
and obtain $\widehat{\mathcal{Y}}_q$\;

\end{algorithm}

\section{Experiments and Results}
\label{sec:experiments}

\subsection{Datasets}

Following existing few-shot medical segmentation studies~\cite{roy2020squeeze,ouyang2022alpnet}, we focused on four abdominal organs consistently available across all datasets: liver, left kidney (LK), right kidney (RK), and spleen.

\textcolor{nblue}{\textbf{In-domain CT dataset.}}
We used 100 abdominal CT scans released with U-Mamba-CT~\cite{umamba2024junma}, comprising 50 training and 50 test cases originating from the FLARE22 Challenge~\cite{flare2022}. The official partition was adopted for in-domain evaluation.

\textcolor{nblue}{\textbf{Cross-domain CT dataset.}}
For cross-domain evaluation, we adopted the 30 abdominal CT test scans from the official test split of the WORD dataset~\cite{luo2022word}.

\textcolor{nblue}{\textbf{Cross-modality MRI dataset.}}
For cross-modality evaluation, we used the 50 abdominal MRI test scans released with U-Mamba-MRI~\cite{umamba2024junma}, derived from the AMOS22 dataset~\cite{amos2022neurips}. These WORD and MRI test scans were used for out-of-distribution (OOD) evaluation.

\textcolor{nblue}{\textbf{Evaluation protocol.}}
We conducted category-level leave-one-class-out evaluation across datasets. Specifically, for each foreground class, the target class was held out from model training, while the remaining classes from the in-domain CT training set were used to train the ICSM. The held-out target class in the U-Mamba-CT training set was used for validation and inference-time hyperparameter selection. After the inference configuration was fixed, the target class was evaluated on the independent U-Mamba-CT test set, WORD test set, and U-Mamba-MRI test set for in-domain, cross-domain, and cross-modality evaluation, respectively. For cross-domain and cross-modality evaluation, the same CT-trained model and fixed inference configuration were directly applied without additional model training or target-dataset-specific hyperparameter tuning.

For each target class and evaluation dataset, 5 subjects were randomly selected as support examples, while the remaining subjects formed a fixed query set. Each selected subject was then used in turn to provide the
single-slice support annotation, yielding 5 one-shot evaluations. For simplicity, for each support subject, the single support slice used in the main experiments was selected at the 50th percentile of the target-organ extent determined from the ground-truth segmentation. Performance is reported as the mean and standard deviation over the 5 evaluations. Segmentation performance was evaluated using the Dice similarity coefficient (DSC, \%) and average symmetric surface distance (ASSD, mm), with higher DSC and lower ASSD indicating better performance.

\textcolor{nblue}{\textbf{Preprocessing.}}
To account for differences in spatial resolution across datasets, each class volume within the known target slice range was uniformly resized to $256\times256\times64$. For image intensity, CT scans were clipped to the range [-175, 350] in Hounsfield units (HU); MRI intensities were clipped to the 0.5th--99.5th percentile range, then z-score normalized based on the mean and standard deviation.

\subsection{Implementation Details}
S2Vol was implemented with the SAM2 Hiera-base-plus backbone (81M) to balance segmentation accuracy and computational efficiency. The learnable ICSM contains 6M parameters and was trained for 200 epochs on an NVIDIA GeForce RTX 2080 Ti GPU with 11 GB memory. Training used the Dice and boundary losses in Eq.~\eqref{eq:training-loss} and AdamW with a learning rate of $1\!\times\!10^{-4}$ and weight decay of $1\!\times\!10^{-7}$. A 1000-iteration linear warm-up was followed by a StepLR schedule with a step size of 1000 and $\gamma=0.9$. During training, GPU-accelerated online 3D augmentation\footnote{Implemented with the \texttt{cornucopia} library, \url{https://github.com/balbasty/cornucopia}.} was first applied to the support and query sub-volumes, from which the 2D slices used as ICSM inputs were then extracted. The augmentation included geometric transformations (flipping, rotation, affine, and elastic deformations) and intensity transformations (gamma correction and additive Gaussian noise).

\begin{figure*}[!t]
  \centering
  \raisebox{-0.5\height}{\includegraphics[width=\textwidth]{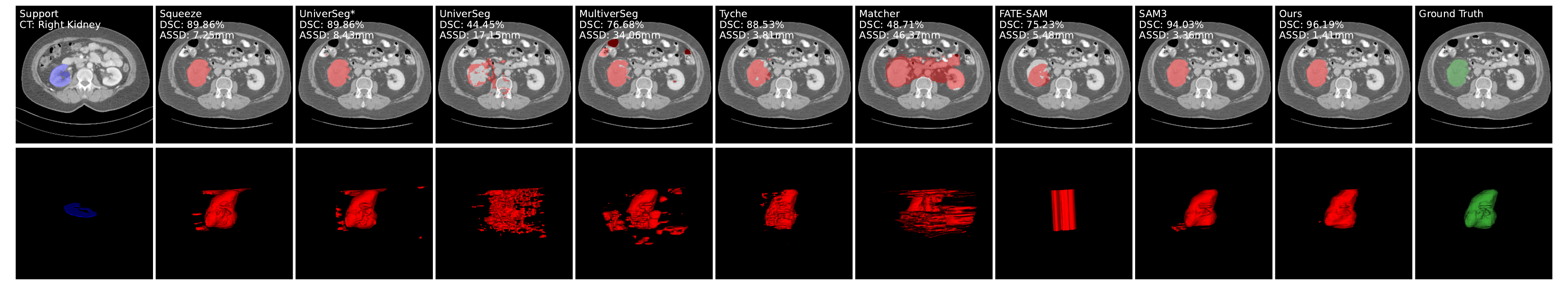}}%
  \makebox[0pt][r]{%
    \raisebox{-0.5\height}{\rotatebox{90}{\normalfont\footnotesize\sffamily\color{black}in-domain}}%
    \hspace{\dimexpr\textwidth-1.5mm\relax}%
  }
  \par\vspace{-1.5mm}
  \raisebox{-0.5\height}{\includegraphics[width=\textwidth]{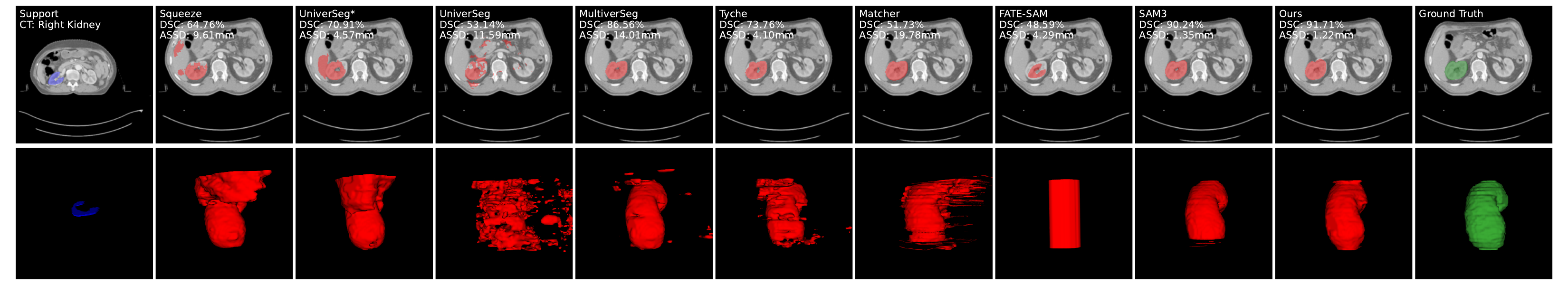}}%
  \makebox[0pt][r]{%
    \raisebox{-0.5\height}{\rotatebox{90}{\normalfont\footnotesize\sffamily\color{black}cross-domain}}%
    \hspace{\dimexpr\textwidth-1.5mm\relax}%
  }
  \par\vspace{-1.5mm}
  \raisebox{-0.5\height}{\includegraphics[width=\textwidth]{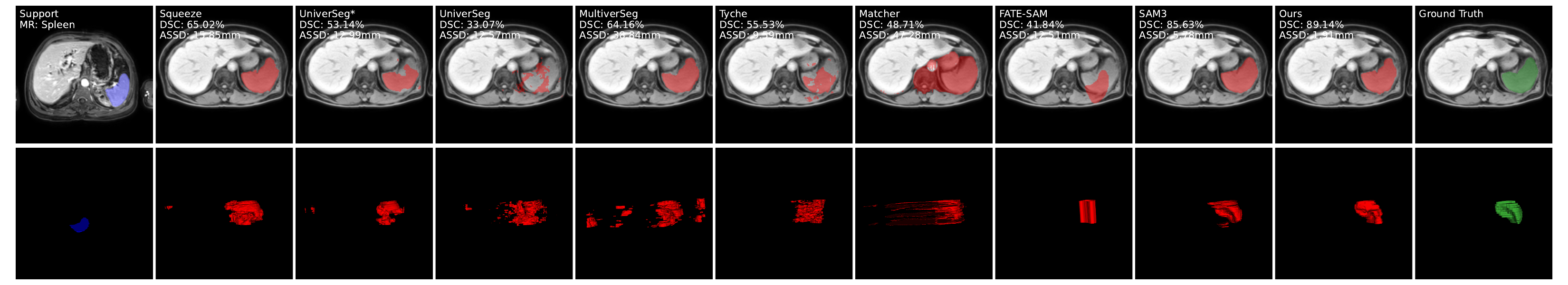}}%
  \makebox[0pt][r]{%
    \raisebox{-0.5\height}{\rotatebox{90}{\normalfont\footnotesize\sffamily\color{black}cross-modality}}%
    \hspace{\dimexpr\textwidth-1.5mm\relax}%
  }
  \vspace{-3mm}
  \caption{Qualitative comparison for the held-out right kidney under in-domain CT (first two rows) and cross-domain CT (second two rows), and for the held-out spleen under cross-modality MR evaluation (last two rows). For each target, the upper row shows representative slice-wise results and the lower row shows the corresponding 3D segmentations.}
  \label{fig:4_3a_visual}
\end{figure*}

\subsection{Comparison with State-of-the-art Methods}
\textcolor{nblue}{\textbf{Comparison methods.}}
We compared S2Vol with three types of methods.
\textbf{Task-trained few-shot methods.}
Squeeze~\cite{roy2020squeeze} and
UniverSeg*~\cite{butoi2023universeg} were both retrained using the same
U-Mamba-CT training set and training settings as S2Vol. Specifically, Squeeze parallelizes squeeze-and-excitation
blocks and convolutions for support-guided feature fusion between its
conditioning and segmentation branches. UniverSeg* employs the
CrossBlock mechanism.

\textbf{Pretrained in-context methods.} We also evaluated UniverSeg~\cite{butoi2023universeg},
Tyche~\cite{rakic2024tyche}, and
MultiverSeg~\cite{wong2025multiverseg} using their publicly released
checkpoints. These models were trained on their private large-scale MegaMedical
collection, comprising over 22k scans for UniverSeg, 73 public datasets
and additional multi-rater data for Tyche, and over 54k scans for
MultiverSeg. UniverSeg uses CrossBlock-based support--query interaction
and meta-training across diverse medical segmentation tasks to enable
training-free adaptation to unseen tasks. Tyche generates diverse
stochastic predictions to represent segmentation uncertainty.
MultiverSeg further unifies in-context and interactive segmentation
through diverse contextual inputs and large-scale training across
heterogeneous biomedical datasets.

\textbf{Foundation-model-based methods.} Matcher~\cite{liu2023matcher} combines SAM ViT-H/16 (636M) with DINOv2
ViT-L/14 (304M) for training-free in-context segmentation.
FATE-SAM~\cite{he2025fatesam} uses SAM2 Hiera-Large (224M) for volumetric in-context segmentation, while SAM3~\cite{sam3_iclr2026} combines concept-level prompting with video tracking for volumetric propagation (848M).

For a fair comparison, all methods were evaluated using the same support and query splits and the same annotated support slice whenever applicable. No query-specific annotated context was provided. For SAM3, the single support slice and its mask were provided directly as context for volumetric tracking. For FATE-SAM, the single external support pair was replicated to meet the context input requirements, without retrieving additional support pairs or introducing extra annotations. Method-specific preprocessing and inference procedures followed their respective implementations while preserving the same one-shot annotation budget. For the 2D baselines, predictions were generated independently for each query slice and then assembled into 3D segmentation volumes for evaluation.

\textcolor{nblue}{\textbf{In-domain Results.}} Table~\ref{tab:main_results} shows that S2Vol achieves the highest mean DSC of 80.19\% and the lowest mean ASSD of 8.17~mm on the U-Mamba-CT test set. It exceeds the best task-trained few-shot, pretrained in-context, and foundation-model-based baselines by 20.80, 21.32, and 5.26 DSC points, respectively, while reducing SAM3's mean ASSD from 10.03 to 8.17~mm. S2Vol achieves the highest DSC for the right kidney, liver, and spleen and the lowest ASSD for all organs; SAM3 achieves a slightly higher left-kidney DSC (81.92\% versus 81.57\%). 

For qualitative analysis, Figure~\ref{fig:4_3a_visual} shows the corresponding results for the right kidney in the first two rows, with 2D visualizations and 3D segmentations, respectively. S2Vol yields a more coherent volumetric segmentation, while several baselines produce isolated false-positive regions.

\begin{table*}[t]
\centering
\caption{
Comparison with state-of-the-art methods under the in-domain CT,
cross-domain CT, and cross-modality MR settings.
The upper and lower panels report DSC and ASSD, respectively.
Per-organ results are reported as mean $\pm$ standard deviation over 5 one-shot evaluations.
LK: left kidney; RK: right kidney.
Bold and underlined values denote the best and second-best results
in each column, respectively.
}
\label{tab:main_results}
\renewcommand{\arraystretch}{1.05}
\setlength{\tabcolsep}{2.5pt}

\resizebox{\textwidth}{!}{%
\begin{tabular}{@{}l *{15}{c}@{}}
\toprule

& \multicolumn{5}{c}{\textbf{In-domain (CT)}}
& \multicolumn{5}{c}{\textbf{Cross-domain (CT)}}
& \multicolumn{5}{c}{\textbf{Cross-modality (MR)}} \\
\cmidrule[1.2pt](lr){2-6}
\cmidrule[1.2pt](lr){7-11}
\cmidrule[1.2pt](l){12-16}

\textbf{Method}
& LK & RK & Liver & Spleen & Mean
& LK & RK & Liver & Spleen & Mean
& LK & RK & Liver & Spleen & Mean \\

\cmidrule[1.2pt](lr){2-6}
\cmidrule[1.2pt](lr){7-11}
\cmidrule[1.2pt](l){12-16}
\multicolumn{16}{c}{\textbf{DSC (\%) $\uparrow$}} \\

\multicolumn{16}{c}{
  \textit{\scriptsize I. Task-trained few-shot method}
} \\

Squeeze
& $67.97 \pm 4.14$
& $51.03 \pm 5.64$
& $42.75 \pm 2.34$
& $\underline{74.35 \pm 4.33}$
& $59.02$
& $57.51 \pm 2.05$
& $37.03 \pm 5.42$
& $53.87 \pm 1.64$
& $67.16 \pm 3.02$
& $53.89$
& $52.46 \pm 2.09$
& $43.36 \pm 3.77$
& $16.37 \pm 2.24$
& $\underline{54.16 \pm 2.08}$
& $41.59$ \\

UniverSeg*
& $60.08 \pm 2.33$
& $50.23 \pm 9.90$
& $72.60 \pm 4.02$
& $54.67 \pm 8.42$
& $59.39$
& $64.81 \pm 1.05$
& $46.59 \pm 9.46$
& $69.70 \pm 1.17$
& $\underline{69.65 \pm 4.64}$
& $62.69$
& $50.11 \pm 14.97$
& $46.38 \pm 5.19$
& $64.32 \pm 0.47$
& $48.84 \pm 3.94$
& $52.41$ \\

\multicolumn{16}{c}{
  \textit{\scriptsize II. Pretrained in-context method}
} \\

UniverSeg
& $33.97 \pm 2.81$
& $29.13 \pm 6.61$
& $46.11 \pm 3.47$
& $27.84 \pm 5.59$
& $34.26$
& $38.16 \pm 1.33$
& $42.14 \pm 5.50$
& $49.24 \pm 3.69$
& $31.37 \pm 5.43$
& $40.23$
& $30.46 \pm 4.12$
& $30.99 \pm 4.88$
& $39.27 \pm 2.61$
& $26.53 \pm 6.07$
& $31.81$ \\

MultiverSeg
& $54.14 \pm 8.13$
& $49.27 \pm 9.87$
& $77.68 \pm 2.21$
& $54.39 \pm 10.67$
& $58.87$
& $70.02 \pm 2.75$
& $71.64 \pm 3.78$
& $\underline{78.71 \pm 3.46}$
& $68.60 \pm 4.07$
& $\underline{72.24}$
& $53.70 \pm 8.54$
& $43.98 \pm 7.05$
& $\underline{66.59 \pm 3.91}$
& $52.49 \pm 4.84$
& $54.19$ \\

Tyche
& $49.12 \pm 4.65$
& $45.68 \pm 12.61$
& $63.58 \pm 4.89$
& $49.56 \pm 4.52$
& $51.99$
& $63.55 \pm 1.49$
& $66.52 \pm 5.95$
& $72.33 \pm 2.61$
& $60.70 \pm 4.83$
& $65.78$
& $50.46 \pm 16.15$
& $46.91 \pm 14.39$
& $63.33 \pm 1.63$
& $50.00 \pm 4.27$
& $52.68$ \\

\multicolumn{16}{c}{
  \textit{\scriptsize III. Foundation-model-based method}
} \\

Matcher
& $37.44 \pm 3.57$
& $35.42 \pm 8.34$
& $43.70 \pm 5.48$
& $19.80 \pm 5.37$
& $34.09$
& $28.42 \pm 1.96$
& $34.48 \pm 8.34$
& $44.82 \pm 1.46$
& $25.27 \pm 3.27$
& $33.25$
& $28.24 \pm 10.45$
& $37.68 \pm 9.33$
& $44.95 \pm 1.66$
& $25.27 \pm 10.25$
& $34.08$ \\

FATE-SAM
& $29.03 \pm 3.64$
& $22.88 \pm 10.83$
& $43.31 \pm 4.94$
& $28.15 \pm 3.89$
& $30.84$
& $37.76 \pm 2.31$
& $36.99 \pm 5.10$
& $46.66 \pm 0.60$
& $34.25 \pm 7.47$
& $38.91$
& $29.99 \pm 8.99$
& $30.83 \pm 7.09$
& $46.60 \pm 1.34$
& $36.51 \pm 2.01$
& $35.98$ \\

SAM3
& $\mathbf{81.92 \pm 3.49}$
& $\underline{77.75 \pm 5.46}$
& $\underline{81.46 \pm 9.56}$
& $58.60 \pm 7.71$
& $\underline{74.93}$
& $\mathbf{77.78 \pm 9.07}$
& $\mathbf{82.97 \pm 5.77}$
& $50.19 \pm 27.14$
& $55.39 \pm 19.85$
& $66.58$
& $\underline{62.26 \pm 21.76}$
& $\underline{57.38 \pm 25.47}$
& $53.42 \pm 10.43$
& $52.21 \pm 10.92$
& $\underline{56.32}$ \\

Ours\
& $\underline{81.57 \pm 1.23}$\
& $\mathbf{80.40 \pm 5.53}$\
& $\mathbf{82.21 \pm 0.99}$\
& $\mathbf{76.60 \pm 3.20}$\
& $\mathbf{80.19}$
& $\underline{71.15 \pm 1.23}$
& $\underline{78.49 \pm 6.93}$
& $\mathbf{81.53 \pm 1.71}$
& $\mathbf{77.91 \pm 1.50}$
& $\mathbf{77.27}$
& $\mathbf{70.56 \pm 3.84}$
& $\mathbf{63.16 \pm 3.65}$
& $\mathbf{72.94 \pm 1.47}$
& $\mathbf{68.39 \pm 2.11}$
& $\mathbf{68.76}$ \\

\cmidrule(lr){2-6}
\cmidrule(lr){7-11}
\cmidrule(l){12-16}
\multicolumn{16}{c}{\textbf{ASSD (mm) $\downarrow$}} \\

\multicolumn{16}{c}{
  \textit{\scriptsize I. Task-trained few-shot method}
} \\

Squeeze
& $11.99 \pm 1.63$
& $21.94 \pm 3.75$
& $14.53 \pm 2.01$
& $\underline{12.24 \pm 4.82}$
& $15.18$
& $7.33 \pm 0.50$
& $14.14 \pm 1.46$
& $10.52 \pm 0.61$
& $7.45 \pm 0.70$
& $9.86$
& $20.33 \pm 1.23$
& $25.96 \pm 2.90$
& $22.54 \pm 1.99$
& $24.18 \pm 1.40$
& $23.25$ \\

UniverSeg*
& $11.59 \pm 1.74$
& $18.09 \pm 5.81$
& $16.02 \pm 3.92$
& $15.64 \pm 5.70$
& $15.33$
& $5.02 \pm 0.14$
& $7.94 \pm 1.46$
& $8.35 \pm 0.34$
& $\underline{5.30 \pm 1.38}$
& $6.65$
& $20.50 \pm 2.65$
& $19.91 \pm 2.10$
& $16.87 \pm 1.54$
& $22.57 \pm 2.95$
& $19.96$ \\

\multicolumn{16}{c}{
  \textit{\scriptsize II. Pretrained in-context method}
} \\

UniverSeg
& $28.35 \pm 1.17$
& $31.88 \pm 5.35$
& $24.41 \pm 4.47$
& $28.57 \pm 1.40$
& $28.30$
& $12.92 \pm 0.82$
& $12.54 \pm 1.04$
& $12.39 \pm 0.73$
& $12.61 \pm 0.94$
& $12.61$
& $23.92 \pm 0.99$
& $26.45 \pm 2.38$
& $19.18 \pm 1.41$
& $27.72 \pm 2.22$
& $24.32$ \\

MultiverSeg
& $36.76 \pm 11.01$
& $45.09 \pm 7.01$
& $14.97 \pm 3.41$
& $27.12 \pm 5.03$
& $30.98$
& $11.21 \pm 2.46$
& $12.89 \pm 1.82$
& $\underline{7.35 \pm 0.63}$
& $9.15 \pm 1.21$
& $10.15$
& $40.07 \pm 8.60$
& $44.00 \pm 8.15$
& $\underline{16.14 \pm 1.29}$
& $28.49 \pm 4.10$
& $32.18$ \\

Tyche
& $14.32 \pm 1.95$
& $17.16 \pm 6.35$
& $20.58 \pm 5.72$
& $16.89 \pm 1.69$
& $17.24$
& $5.95 \pm 0.33$
& $5.59 \pm 1.11$
& $7.83 \pm 0.33$
& $5.88 \pm 1.06$
& $\underline{6.31}$
& $16.16 \pm 2.05$
& $\underline{16.75 \pm 1.05}$
& $16.97 \pm 1.56$
& $21.67 \pm 2.64$
& $\underline{17.89}$ \\

\multicolumn{16}{c}{
  \textit{\scriptsize III. Foundation-model-based method}
} \\

Matcher
& $45.69 \pm 2.85$
& $53.51 \pm 8.08$
& $50.41 \pm 6.00$
& $84.30 \pm 7.26$
& $58.48$
& $23.80 \pm 0.45$
& $23.52 \pm 3.59$
& $23.25 \pm 0.43$
& $33.24 \pm 3.34$
& $25.95$
& $42.34 \pm 4.23$
& $46.14 \pm 2.75$
& $37.08 \pm 1.82$
& $57.86 \pm 13.79$
& $45.86$ \\

FATE-SAM
& $18.17 \pm 1.82$
& $24.17 \pm 8.31$
& $28.09 \pm 5.59$
& $22.55 \pm 3.15$
& $23.25$
& $5.75 \pm 0.38$
& $6.66 \pm 0.32$
& $11.30 \pm 0.38$
& $8.14 \pm 1.69$
& $7.96$
& $20.47 \pm 2.95$
& $20.48 \pm 2.88$
& $22.97 \pm 2.03$
& $26.81 \pm 1.22$
& $22.68$ \\

SAM3
& $\underline{8.15 \pm 1.92}$
& $\underline{8.70 \pm 4.67}$
& $\underline{8.96 \pm 5.01}$
& $14.31 \pm 5.20$
& $\underline{10.03}$
& $\underline{4.69 \pm 1.85}$
& $\underline{3.39 \pm 1.12}$
& $18.73 \pm 12.20$
& $6.95 \pm 2.85$
& $8.44$
& $\underline{15.87 \pm 5.77}$
& $\mathbf{16.42 \pm 1.93}$
& $21.07 \pm 7.27$
& $\underline{20.10 \pm 2.61}$
& $18.36$ \\

Ours\
& $\mathbf{6.40 \pm 0.81}$\
& $\mathbf{7.03 \pm 2.44}$\
& $\mathbf{8.95 \pm 1.05}$\
& $\mathbf{10.30 \pm 3.41}$\
& $\mathbf{8.17}$
& $\mathbf{4.50 \pm 0.40}$
& $\mathbf{3.24 \pm 1.52}$
& $\mathbf{5.24 \pm 0.30}$
& $\mathbf{3.76 \pm 0.27}$
& $\mathbf{4.19}$
& $\mathbf{13.20 \pm 1.31}$
& $17.49 \pm 1.93$
& $\mathbf{15.39 \pm 1.55}$
& $\mathbf{19.29 \pm 0.81}$
& $\mathbf{16.34}$ \\
\bottomrule
\end{tabular}%
}
\end{table*}

\begin{figure}[!t]
  \centering
  \includegraphics[width=\columnwidth]{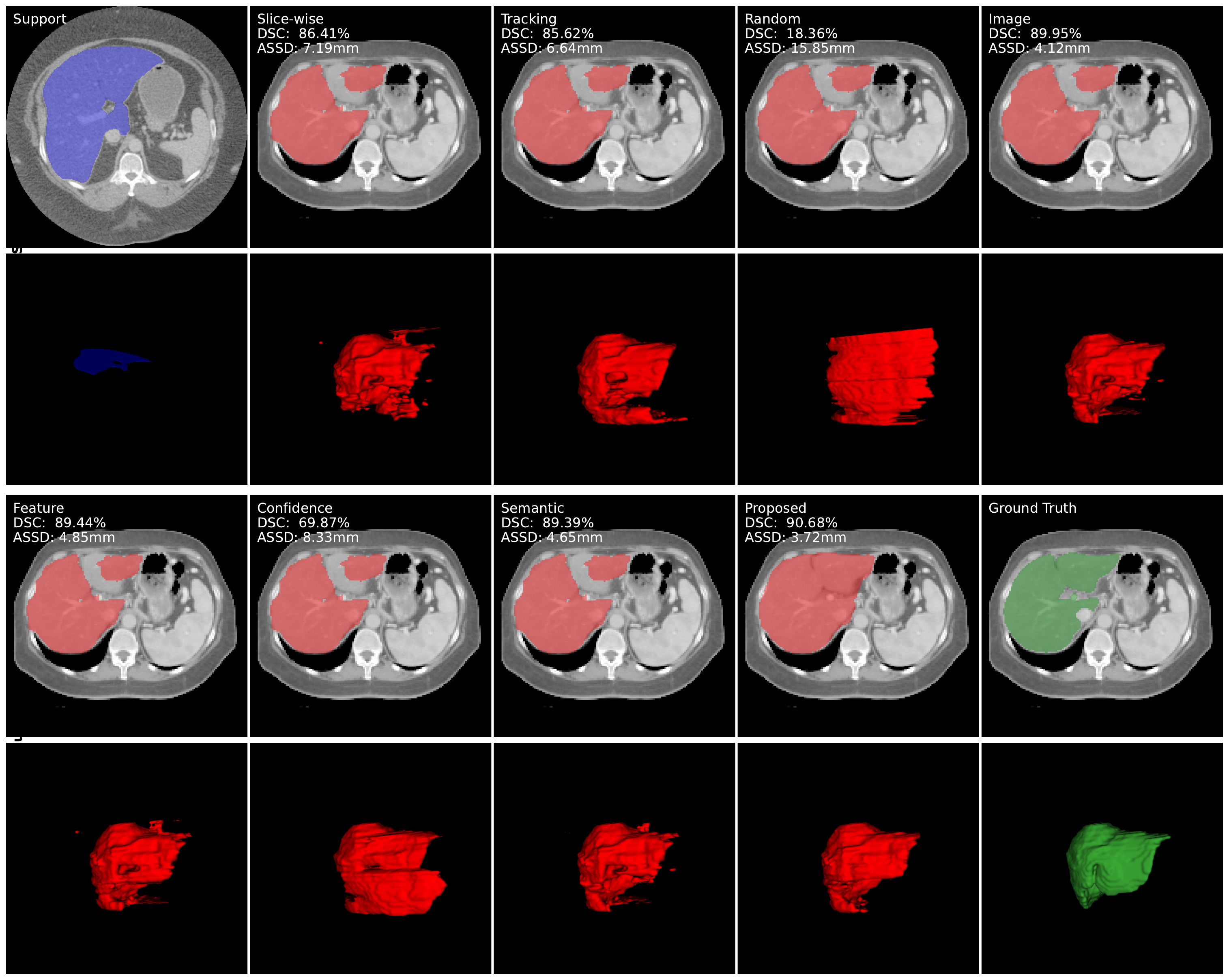}
  
  \caption{Visual comparison of ablation settings for liver segmentation under the held-out-class validation setting. For each pair of rows, the first and second rows show slice-wise results and the corresponding 3D segmentations, respectively. The columns show the support example, slice-wise baseline, tracking baseline, random, image-similarity, feature-similarity, confidence, semantic-consensus, and proposed setting, followed by the ground-truth segmentation.}
  \label{fig:ablation_failure_case_vis3d}
\end{figure}

\textcolor{nblue}{\textbf{Cross-domain Results.}} On the WORD test set, S2Vol achieves the highest mean DSC of 77.27\% and the lowest mean ASSD of 4.19~mm. It exceeds the best task-trained few-shot, pretrained in-context, and foundation-model-based baselines by 14.58, 5.03, and 10.69 DSC points, respectively, and achieves a lower mean ASSD than the second-best result from Tyche (4.19 versus 6.31~mm). SAM3 achieves the highest DSC for both kidneys, whereas S2Vol achieves the highest DSC for the liver and spleen and the lowest ASSD for all four organs.

\textcolor{nblue}{\textbf{Cross-modality Results.}} On the U-Mamba-MRI test set, S2Vol achieves the highest mean DSC of 68.76\%, exceeding the best task-trained few-shot, pretrained in-context, and foundation-model-based baselines by 16.35, 14.57, and 12.44 points, respectively. It also obtains the lowest mean ASSD of 16.34~mm, compared with 17.89~mm for Tyche. S2Vol achieves the highest DSC for all organs and the lowest ASSD for the left kidney, liver, and spleen; SAM3 achieves a slightly lower right-kidney ASSD (16.42 versus 17.49~mm). 

For qualitative analysis, the last two rows of Figure~\ref{fig:4_3a_visual} show the corresponding spleen results. In the representative MR case, S2Vol yields a more coherent 3D mask, whereas several baselines produce fragmented or irregular regions.

\begin{table*}[t]
\centering
\caption{
Ablation study of S2Vol under the held-out-class validation setting. T: volumetric tracking; R: memory-bank refinement; Q: confidence verification; S: cross-slice semantic consensus. Per-organ results are reported as mean $\pm$ standard deviation over 5 one-shot evaluations. Bold values indicate the best results.
}
\label{tab:component_ablation}
\resizebox{\textwidth}{!}{
\begin{tabular}{@{}lcccc l *{5}{c} *{5}{c}@{}}
\toprule
& \multicolumn{4}{c}{Strategy}
& \multirow{2}{*}{Anchor criterion}
& \multicolumn{5}{c}{DSC (\%) $\uparrow$}
& \multicolumn{5}{c}{ASSD (mm) $\downarrow$} \\
\cmidrule(lr){2-5}
\cmidrule(lr){7-11}
\cmidrule(l){12-16}
Method
& T & R & Q & S
&
& LK & RK & Liver & Spleen & Mean
& LK & RK & Liver & Spleen & Mean \\
\midrule

Slice-wise
& & & & &
& $72.85 \pm 4.54$ & $71.68 \pm 9.09$ & $79.84 \pm 1.27$ & $73.84 \pm 3.69$ & 74.55
& $10.85 \pm 1.65$ & $13.18 \pm 4.24$ & $10.12 \pm 1.65$ & $12.73 \pm 5.09$ & 11.72 \\

Tracking
& $\checkmark$ & & & &
& $74.71 \pm 3.00$ & $74.30 \pm 5.13$ & $79.72 \pm 1.31$ & $73.17 \pm 3.35$ & 75.47
& $8.79 \pm 1.19$ & $9.31 \pm 2.37$ & $10.24 \pm 0.50$ & $10.34 \pm 2.15$ & 9.67 \\

\midrule

Random
& $\checkmark$ & $\checkmark$ & & & random
& $54.33 \pm 2.81$ & $49.44 \pm 5.51$ & $47.47 \pm 1.52$ & $55.66 \pm 4.71$ & 51.72
& $15.34 \pm 1.76$ & $16.92 \pm 2.38$ & $20.07 \pm 0.97$ & $16.02 \pm 3.71$ & 17.09 \\

Image
& $\checkmark$ & $\checkmark$ & & & similarity
& $77.32 \pm 3.59$ & $75.20 \pm 7.42$ & $81.85 \pm 1.85$ & $74.44 \pm 2.99$ & 77.20
& $8.71 \pm 1.58$ & $10.52 \pm 3.74$ & $9.10 \pm 1.43$ & $11.47 \pm 4.00$ & 9.95 \\

Feature
& $\checkmark$ & $\checkmark$ & & & similarity
& $76.12 \pm 3.52$ & $74.53 \pm 8.28$ & $81.79 \pm 1.06$ & $76.09 \pm 3.21$ & 77.13
& $8.96 \pm 1.50$ & $10.82 \pm 3.62$ & $9.56 \pm 1.52$ & $10.80 \pm 3.98$ & 10.04 \\

\midrule

Confidence
& $\checkmark$ & $\checkmark$ & $\checkmark$ & & confidence
& $63.24 \pm 3.04$ & $64.52 \pm 5.42$ & $66.99 \pm 1.74$ & $66.94 \pm 4.21$ & 65.42
& $13.45 \pm 1.41$ & $12.53 \pm 1.81$ & $13.17 \pm 0.84$ & $12.88 \pm 3.40$ & 13.01 \\

Semantic
& $\checkmark$ & $\checkmark$ & & $\checkmark$ & consensus
& $77.94 \pm 2.90$ & $78.53 \pm 5.62$ & $81.19 \pm 1.02$ & $73.85 \pm 3.56$ & 77.88
& $8.38 \pm 1.32$ & $8.52 \pm 2.48$ & $9.34 \pm 1.63$ & $11.74 \pm 3.96$ & 9.50 \\

Proposed
& $\checkmark$ & $\checkmark$ & $\checkmark$ & $\checkmark$ & two-stage
& $\mathbf{81.09 \pm 1.01}$ & $\mathbf{79.50 \pm 5.47}$ & $\mathbf{82.67 \pm 0.95}$ & $\mathbf{77.30 \pm 2.98}$ & \textbf{80.14}
& $\mathbf{7.06 \pm 0.71}$ & $\mathbf{7.37 \pm 2.23}$ & $\mathbf{8.83 \pm 0.88}$ & $\mathbf{9.84 \pm 3.26}$ & \textbf{8.27} \\

\bottomrule
\end{tabular}
}
\end{table*}

\subsection{Ablation Study}
We conducted ablation and sensitivity analyses under the held-out-class
validation setting to assess the contributions of the proposed volumetric
tracking and inference-time verification strategies. Specifically, we
evaluated the effects of volumetric tracking, memory-bank refinement,
confidence verification, and cross-slice semantic consensus, and further
analyzed the sensitivity to the confidence retention ratio and support-slice
location. We additionally evaluated the inference-time computational overhead
of S2Vol.

\textcolor{nblue}{\textbf{Effect of Inference-Time Verification.}}
Table~\ref{tab:component_ablation} reports the effects of volumetric tracking, memory-bank refinement, confidence verification, and cross-slice semantic consensus. Compared with independent slice-wise segmentation, volumetric
tracking improves the mean DSC from 74.55\% to 75.47\% and reduces the mean ASSD from 11.72~mm to 9.67~mm. The effectiveness of memory-bank refinement depends strongly on the anchor-selection criterion. Random selection substantially degrades the mean DSC to 51.72\% and increases the mean ASSD to 17.09~mm. In contrast, image- and feature-similarity criteria improve the mean DSC to 77.20\% and 77.13\%, respectively, although their mean ASSD values remain slightly higher than that of tracking alone. Cross-slice semantic consensus provides the best performance among the individual verification criteria, achieving a mean DSC of 77.88\% and a mean ASSD of 9.50~mm. With both verification stages, S2Vol achieves a mean DSC of 80.14\% and a mean ASSD of 8.27~mm. This corresponds to an improvement of 4.67 percentage points in DSC and a reduction of 1.40~mm in ASSD compared with tracking alone. This suggests that confidence and semantic consistency provide complementary criteria for selecting anchors for volumetric propagation.

\begin{figure}[!t]
  \centering
  \includegraphics[width=\columnwidth]{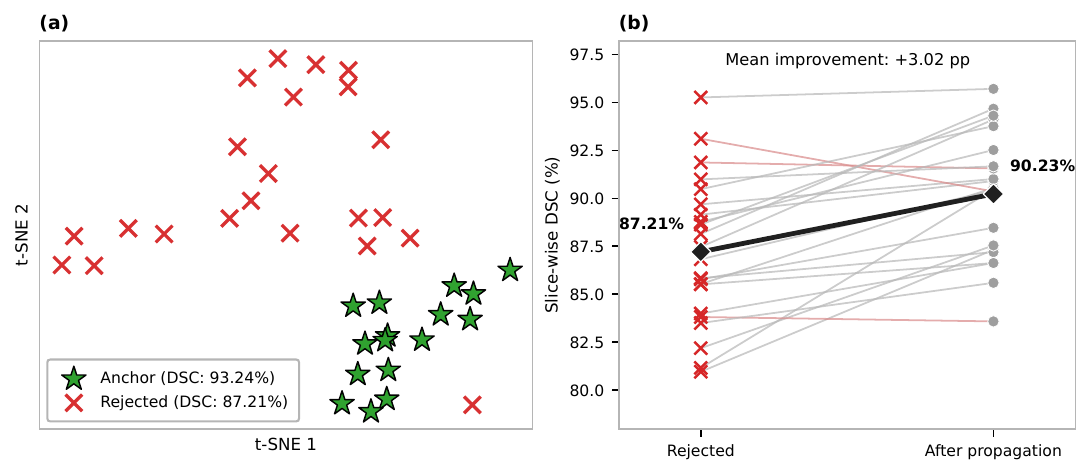}
  \caption{Semantic verification and verified-anchor propagation.
  (a) t-SNE projection of object-level representations, where green stars and red crosses denote verified anchors and rejected candidates, respectively.
  (b) Slice-wise Dice scores of rejected candidate predictions before propagation and the corresponding predictions after propagation, where gray and red lines denote slices with increased and decreased Dice, respectively, and the bold black line denotes the mean Dice.}
  \label{fig:ablation_failure_case_tsne}
\end{figure}

Furthermore, Figure~\ref{fig:ablation_failure_case_vis3d} shows that, in the representative
case, random and confidence-only anchor selection produce spatially distorted
masks, whereas the proposed two-stage verification yields a more coherent 3D
reconstruction. Figure~\ref{fig:ablation_failure_case_tsne} provides a complementary slice-level analysis of the verified anchors and rejected candidates. In the t-SNE map, verified anchors form a compact cluster and have a higher mean slice-wise DSC than rejected candidates (93.24\% versus 87.21\%). Overall, propagation from the verified anchors increases the mean slice-wise DSC of the rejected candidates from 87.21\% to 90.23\% (+3.02 percentage points), despite variation across individual slices.

\begin{figure}[!t]
  \centering
  \subfloat{
    \includegraphics[width=0.47\columnwidth]
    {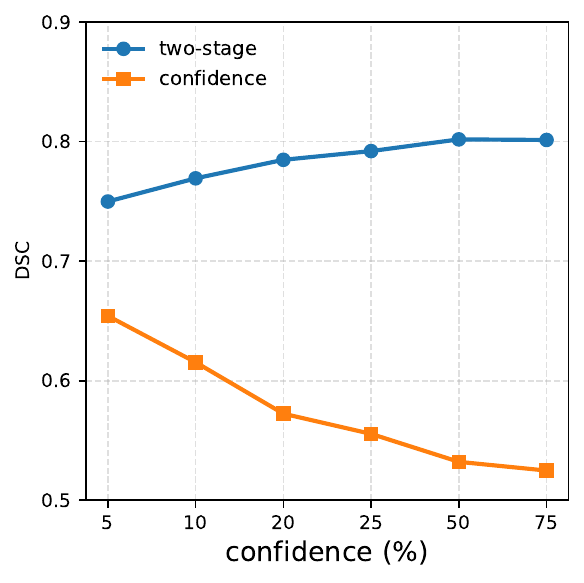}
  }
  \subfloat{
    \includegraphics[width=0.47\columnwidth]
    {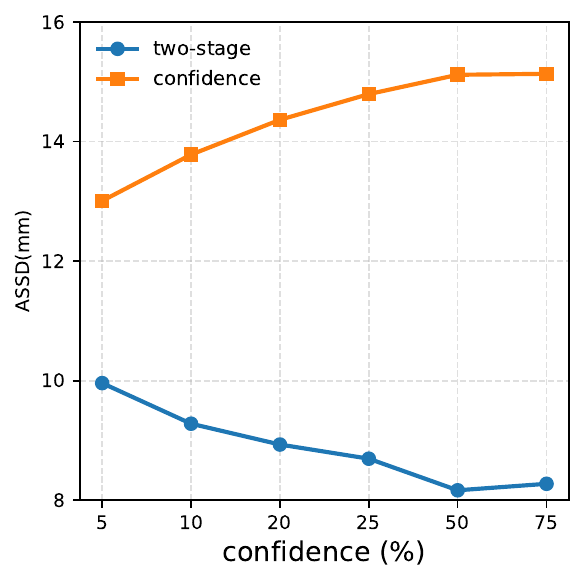}
  }

  \vspace{-3mm}
  \caption{Performance sensitivity of confidence-only and two-stage verification under different confidence-retention ratios.}
  \label{fig:ablation_confidence}
\end{figure}

\textcolor{nblue}{\textbf{Effect of the Confidence Retention Ratio.}}
Figure~\ref{fig:ablation_confidence} plots the average performance across all targets under the held-out-class validation setting for confidence-only and two-stage verification with different confidence retention ratios. The confidence retention ratio $\tau_c$ denotes the proportion of candidates retained after ranking them according to confidence scores.

With confidence-only verification, increasing $\tau_c$ from 5\% to 75\% decreases the mean DSC from 65.42\% to 52.48\% and increases the mean ASSD from 13.01~mm to 15.14~mm. This trend suggests that confidence provides only coarse quality screening, and retaining more candidates based solely on confidence may introduce semantically unreliable predictions for volumetric propagation. In contrast, cross-slice semantic consensus further filters the confidence-verified candidates according to their semantic consistency. For two-stage verification, the mean DSC increases from 74.99\% at $\tau_c=5\%$ to 80.14\% at $\tau_c=50\%$, while the mean ASSD decreases from 9.96 to 8.27~mm. Further increasing $\tau_c$ to 75\% results in only marginal changes, with a mean DSC of 80.12\% and a mean ASSD of 8.28~mm. We therefore selected $\tau_c=50\%$ as the fixed confidence-retention ratio for final evaluation. These results indicate that confidence screening and cross-slice semantic consensus play complementary roles: the former provides coarse candidate filtering, while the latter suppresses semantic outliers within the retained candidate set.

\begin{figure}[!t]
  \centering
  \subfloat{
    \includegraphics[width=0.47\columnwidth]
    {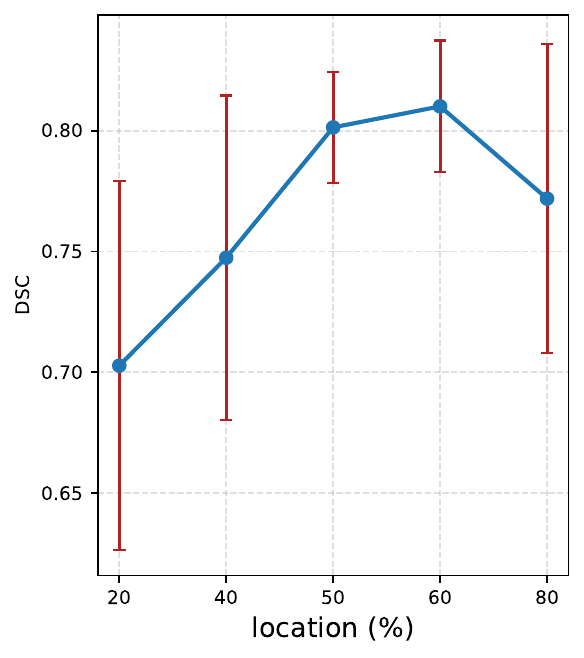}
  }
  \subfloat{
    \includegraphics[width=0.47\columnwidth]
    {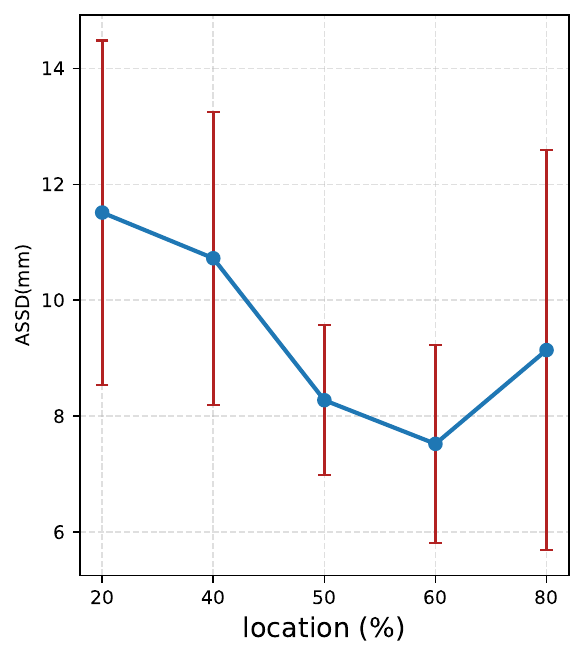}
  }

  \vspace{-3mm}
  \caption{
  Performance sensitivity of S2Vol using a single support slice selected at different percentiles of the target-organ extent.
  }
  \label{fig:ablation_loc}
\end{figure}

\textcolor{nblue}{\textbf{Analysis of Support-slice Location.}}
Figure~\ref{fig:ablation_loc} analyzes the sensitivity of S2Vol to support-slice location under the held-out-class validation setting. Support slices were selected at different percentiles of the target-organ extent (20th--80th), while the 50th percentile corresponds to the location used in the main experiments. Performance generally improves as the support slice moves from the peripheral region toward the central region. Specifically, the mean DSC increases from 70.27\% at the 20th percentile to 80.14\% and 81.01\% at the 50th and 60th percentiles, respectively, while the corresponding mean ASSD decreases from 11.51~mm to 8.27~mm and 7.52~mm. Performance subsequently decreases at the 80th percentile, reaching a mean DSC of 77.19\% and a mean ASSD of 9.14~mm. Although the 60th percentile achieves a slightly higher mean performance, the 50th-percentile location exhibits the lowest variability across the evaluated splits, with a DSC standard deviation of 2.29 percentage points and an ASSD standard deviation of 1.30~mm. Overall, these results indicate that central support slices are associated with better performance than peripheral slices and that the standardized 50th-percentile location used in the main experiments provides stable performance across the evaluated splits.

\subsection{Inference-Time Efficiency}
\label{sec:inference_time}
Table~\ref{tab:inference_efficiency} reports the inference efficiency of the tracking-only baseline and S2Vol. S2Vol increases latency from 8.96 to 13.00~s per volume (45.1\% overhead), while both methods have 87.0~M parameters and require 4.28~GiB peak GPU memory. Thus, inference-time verification introduces additional runtime without increasing model size or peak memory.

\begin{table}[!t]
\centering
\caption{
Inference efficiency of the tracking-only baseline and S2Vol
on an NVIDIA GeForce RTX 2080 Ti at an input resolution of
$256\!\times\!256\!\times\!64$. Latency is averaged over 10 runs.
}
\label{tab:inference_efficiency}
\setlength{\tabcolsep}{5pt}
\begin{tabular}{@{}lcccc@{}}
\toprule
\textbf{Method}
& \textbf{Latency}
& \textbf{Overhead}
& \textbf{Peak Memory}
& \textbf{Params} \\
& \textbf{(s/volume)}
& \textbf{(\%)}
& \textbf{(GiB)}
& \textbf{(M)} \\
\midrule
Tracking
& 8.96
& --
& 4.28
& 87.0 \\
S2Vol
& 13.00
& $+45.1$
& 4.28
& 87.0 \\
\bottomrule
\end{tabular}
\end{table}

\section{Discussion and Limitations}

S2Vol uses a single shared support slice to guide volumetric segmentation across multiple query volumes. Although this single-slice-to-volume setting reduces the annotation burden, one support slice cannot fully represent variations in appearance, position, shape, or pathology across subjects and modalities. When slice-wise predictions are reused for volumetric propagation, the SAM2 confidence head may assign high confidence to anatomically incorrect masks, allowing errors to spread across neighboring slices. This motivates explicit verification before propagation. Accordingly, S2Vol combines confidence verification with cross-slice semantic consensus. The ablation results further demonstrate the effectiveness of the verification strategy compared with the tracking baseline.

Although S2Vol outperforms the evaluated baselines under cross-modality MR evaluation, its mean DSC decreases from 80.19\% on in-domain CT to 68.76\% on MR. This result suggests that cross-modality transfer remains challenging under single-slice conditioning and motivates modality-aware support normalization or representation alignment. In addition, incorporating verification increases the overall inference latency from 8.96 to 13.00~s per volume (45.1\%). While the model parameters and peak GPU memory remain unchanged, the increased latency indicates additional computational overhead from verification, suggesting the need for more efficient verification strategies.

Another limitation of this work is its reliance on a target slice-range prior. Specifically, for each support subject, the support slice is fixed at the middle of the ground-truth target extent. For each query volume, segmentation is performed on target-containing slices within the known target slice range. Such slice-range information may not be available in practical applications. Future work will therefore investigate automatic identification of target-containing query slices, for example using a lightweight slice-level classifier before segmentation.

Finally, several baselines were pretrained or trained on large-scale datasets, including public data related to the evaluated tasks, which may introduce differences in training exposure across methods. The current evaluation is also limited to large abdominal organs. Smaller or more complex targets may be more challenging for S2Vol under single-slice conditioning. Future work will investigate uncertainty-aware verification and optional sparse correction for small or discontinuous targets when a single support slice is insufficient, as well as further evaluations across a broader range of target sizes and shapes.

\section{Conclusion}

This work presents S2Vol, a shared-support 3D few-shot segmentation framework that decouples semantic conditioning from volumetric propagation. A lightweight ICSM transfers target semantics from a single annotated support slice, while confidence verification and cross-slice semantic consensus identify reliable query anchors for subsequent SAM2 propagation. Across in-domain CT, cross-domain CT, and cross-modality MR settings, S2Vol outperforms the evaluated baselines under the single-slice shared-support setting. These results highlight the potential of verification-guided propagation as a step toward more accurate and generalizable volumetric segmentation with minimal-context annotation.

\bibliographystyle{IEEEtran}
\bibliography{main}

\end{document}